\pdfoutput=1
\documentclass[10pt,twocolumn]{article}
\usepackage[T1]{fontenc}\usepackage[utf8]{inputenc}
\usepackage{mathptmx}\usepackage[scaled=.9]{helvet}
\usepackage[letterpaper,margin=0.8in,columnsep=0.25in]{geometry}
\usepackage{microtype,graphicx,booktabs,amsmath,enumitem,titlesec,caption,xcolor,array}
\usepackage[hidelinks]{hyperref}
\titleformat{\section}{\normalfont\large\bfseries}{\thesection}{0.6em}{}
\titleformat{\subsection}{\normalfont\normalsize\bfseries}{\thesubsection}{0.6em}{}
\titlespacing*{\section}{0pt}{10pt plus 2pt}{4pt}
\titlespacing*{\subsection}{0pt}{7pt plus 2pt}{3pt}
\setlist{leftmargin=1.2em,itemsep=2pt,topsep=3pt,parsep=0pt}
\newcommand{\sqkm}{\,km\textsuperscript{2}}
\hypersetup{pdftitle={Dispatch Early, Keep Reviewing: Persistent False Alarms in Drone Search and Rescue},pdfauthor={Nicholas Cheng}}
\title{\bfseries Dispatch Early, Keep Reviewing:\\Persistent False Alarms in Drone Search and Rescue}
\author{Nicholas Cheng\\\normalsize Independent Researcher}
\date{}
\begin{document}
\maketitle
\begin{abstract}
\noindent A search drone that mistakes a warm treetop for a person may repeat the mistake every time it looks. A rule that sends a ground team after a set number of detections therefore lets weak evidence settle two questions at once: whether the team may leave, and whether a human still checks the image. We separate them. In public thermal flights over 14 forest sites, 10 of 154 false-alarm objects produced 55 of the 88 repeat detections, so a count can rank candidates but cannot confirm one. A short argument shows why: if a share $w$ of false alarms is as persistent as a person, no number of looks can raise the odds of a person by more than $1/w$, here about 14, and one human review carries almost as much. We carry these rates into paired search simulations with assumed person-detection rates, false-alarm densities and reviewer errors. Leaving early helps mainly by reaching people whom the reviewer wrongly rejects. Dropping the review costs between nothing and 16 minutes at the measured recurrence rates. Across 600 simulated conditions, a policy that dispatches early, keeps reviewing and redirects teams reaches the person in 59\,\% of searches, against 48\,\% when teams wait for every verdict. It also wastes nearly four times the team effort when nobody is missing. When false alarms fill the teams' time, waiting is as fast, provided that reviews are short and an independent second reviewer checks rejections.
\end{abstract}

\section{Introduction}
\begin{figure*}[t]\centering
\includegraphics[width=\textwidth]{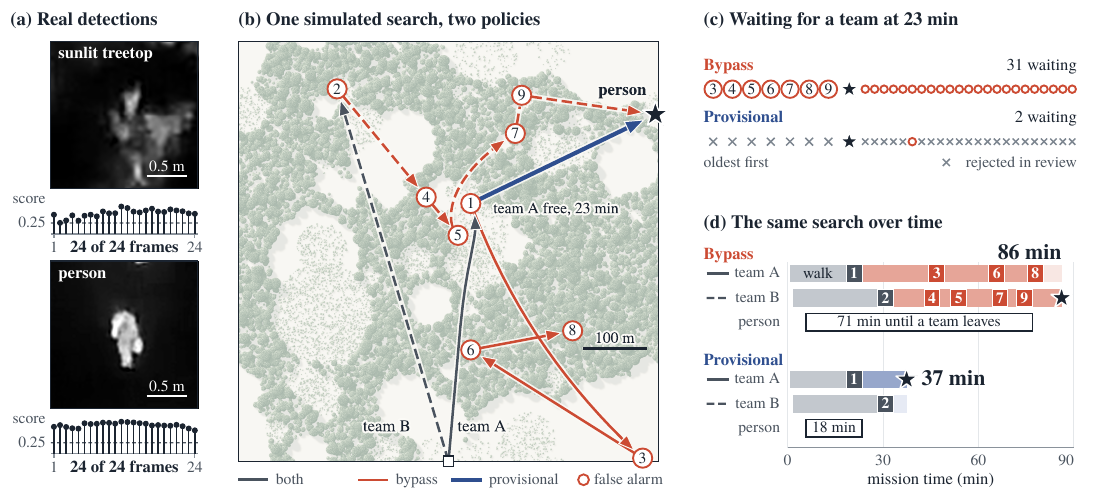}
\caption{\textbf{Without review, teams walk from one false alarm to the next while the person waits.} One example from the synthetic stress regime, not an average. (a)~Thermal crops from two BAMBI flights~\cite{bambidata}, chosen because all 24 later frames score 0.25 or more. (b)~One simulated search with two teams that may leave on two hits, with review omitted (bypass) or continued (provisional). Numbers give the order of trips to false alarms; three walks are drawn bent to pass a mark, and unfinished ones are omitted. (c)~Candidates waiting when team~A becomes free. (d)~A team arrives after 86\,min with bypass and 37 with provisional dispatch; waiting for each verdict would have taken 34. Pale ends are unfinished walks.}\label{fig:example}
\end{figure*}

A search drone passes over a sunlit treetop, and its thermal detector reports a person. The drone looks again and the detector reports the person again, because the treetop is still warm. A ground team sets out, and a second warm treetop soon takes the second team. When another drone finds the missing person, nobody is left to send (Fig.~\ref{fig:example}).

Looking twice removes errors that change from frame to frame. It does little against an error that belongs to the object. For the drone such a mistake costs seconds; for a ground team it costs the walk and a search of the spot.

Once a candidate has been detected often enough, two questions remain. Does somebody still examine its image, and may a team leave before the verdict? A rule that stops after a set number of positives, proposed for drone search so that no human has to verify each one~\cite{kriheli}, settles both at once. We call the first choice \emph{verification bypass} and the second \emph{provisional dispatch}. Under bypass, an object that keeps triggering the detector can draw a team without anyone having seen its picture. Under provisional dispatch the team also leaves on incomplete evidence, but the review goes on, and a rejection can still withdraw a candidate that is waiting for a team.

This paper follows our earlier study of robot explanations~\cite{saying}, which asked when a robot's recorded evidence licenses a \emph{statement}. Here we ask when it licenses an \emph{action}. Two concerns carry over: repeated outputs are not independent evidence, and the evaluator can itself be wrong. So does the design principle of holding each episode fixed while one factor changes. The data, models and experiments are new.

We measure how often false alarms recur, object by object, and replay simulated searches under policies that differ only in how they handle candidates. We contribute:
\begin{itemize}
\item an object-level measurement of recurring false alarms at 14 forest sites, which shows that hit counts are useful for ordering candidates and unsafe for confirming one;
\item a bound on the evidence that any number of repeated detections can carry, which shows what a review adds that more looks cannot;
\item separate estimates of what the review is worth and of what leaving before the verdict is worth;
\item the condition that decides between them, namely how much of the teams' time false alarms occupy, with a comparison of complete policies by speed and wasted effort.
\end{itemize}
The false-alarm recurrence rates come from public imagery. The rates at which a person is detected, the radio link, false-alarm density, reviewer behavior and team movement are assumptions. We flew no drones, and no reviewer or ground team took part.

\section{Related Work}
Search theory has long counted the time lost to false contacts~\cite{stone,dobbie}, and Kress et al.\ let sensor specificity decide where to look next~\cite{kress}. Kalbaugh lets the searcher commit on an imperfect classification~\cite{kalbaugh}. Kriheli et al.\ let a drone declare a target after a number of positives, with errors assumed independent~\cite{kriheli}. Khosravi et al.\ charge each false alarm a fixed delay for a backup team that is always available~\cite{khosravi}. When teams are few, a false alarm also delays whatever comes after it; that interaction is our subject.

Politser showed that the value of repeating a medical test depends on how reliably its result recurs~\cite{politser}. Planners for mobile sensors have modeled correlated views~\cite{velez,teacy}, and a change of viewpoint can break the correlation~\cite{schedl}. We measure recurrence where the view changes little and carry the rates through to the ground teams.

Whether to verify or send first is an established question in emergency services~\cite{turner,blackstone}. Our policies build on known results for queues of uncertain jobs: serving the strongest signal first~\cite{argon}, reserving servers~\cite{taylor}, and dispatching when a call's priority may be wrong~\cite{mclay}. None of these mechanisms is new. In the work we found, no such queue combines false jobs that repeat their evidence with a verdict that arrives during the trip.

\section{Problem and Policies}\label{sec:problem}
A fleet of drones searches a forest for one missing person for up to 120\,min. A detector score above a permissive threshold raises an \emph{alarm}, and the drone records 24 follow-up frames of the place. A follow-up frame above a stricter threshold is a \emph{hit}. An object with at least one hit is a \emph{candidate}; its hit count is the most hits collected in any one sequence.

A \emph{persistent false alarm} comes from a fixed object that can trigger the detector again. If it produces a hit with probability $r$ per frame and is revisited for $j$ sequences, at least one sequence reaches $m$ hits with probability
\begin{equation}
P_j(m)=1-\bigl(1-\Pr\{\mathrm{Bin}(24,r)\ge m\}\bigr)^j ,
\end{equation}
which approaches one for any $r>0$ while drones return and no verdict removes the object. A higher threshold is no remedy by itself: under trees, one sequence of the simulated person reaches two hits in 80\,\% of cases and six in only 6\,\%.

A human reviewer accepts or rejects each candidate's image, may be wrong in either direction, and would decide the same way if shown the object again. A team walks to one candidate at a time and searches the place. We compare:
\begin{itemize}
\item \textbf{Review-gated:} a team leaves only on an acceptance.
\item \textbf{Bypass:} a candidate with $m$ hits is dispatched without review; weaker ones are still reviewed.
\item \textbf{Provisional:} a team may leave at $m$ hits, and every candidate is reviewed. A rejection removes a waiting candidate but does not stop a walking team.
\item \textbf{Secondary review:} review-gated, with accepted candidates ranked by hits and rejections checked by a second person when no first review is waiting.
\item \textbf{Combined:} provisional dispatch at two hits, with candidates ranked by verdict and hit count, secondary review, and reassignment of walking teams to higher-ranked candidates.
\end{itemize}
Bypass and provisional dispatch differ only in the review, so comparing them at equal $m$ isolates its value. Provisional and review-gated dispatch show what leaving early is worth. We tested 14 policies in all; the others are thresholds of $m=2,4,6$ and partial versions of the combined policy.

The main outcome is \emph{time to arrival}, counted as 120\,min if no team arrives~\cite{royston}; we also report arrival probability. \emph{Waste} is team time spent on anything but the walk that reaches the person. Brackets give 95\,\% intervals.

\begin{figure*}[t]\centering
\includegraphics[width=\textwidth]{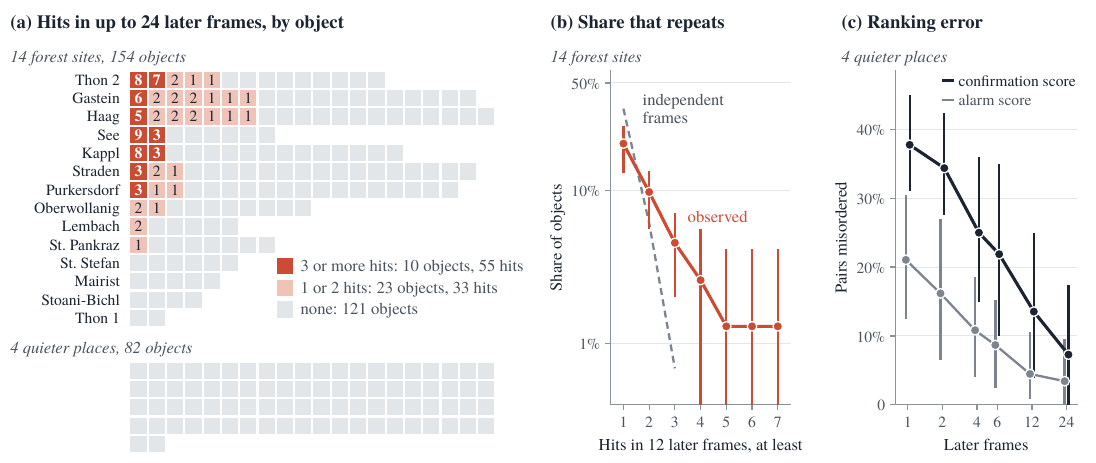}
\caption{\textbf{Most false alarms never produce a hit after the alarm, while a few produce many.} (a)~Hits in up to 24 frames after the alarm; each cell is one forest object. Rows are the 14 BAMBI sites and, below, four forest places of the first collection. (b)~Share of BAMBI objects with at least the given number of hits in 12 frames; dashed, the share expected from independent frames with the same mean rate. (c)~Share of pairs in the first collection in which a false alarm outranks a person, ties counted as half. Bars are 95\,\% intervals with sites or flights resampled.}\label{fig:recur}
\end{figure*}

\section{Do False Alarms Repeat?}\label{sec:recur}
We used two public collections of nadir thermal flights in which a camera with known position saw the same ground repeatedly. The first~\cite{aosdata} covers four forest places and one open field. The second, BAMBI~\cite{bambidata,bambi}, was recorded for wildlife monitoring in Austria; we use 29 flights at 18 sites. We ran one person detector (YOLO11s, trained on a third data set~\cite{hituav}) on every frame, took the first score of 0.25 or more on an object as its alarm, and followed the spot through later frames about 1\,m apart. A later score of 0.6 or more is a hit. The BAMBI analysis rests on 154 forest objects at 14 sites, all inspected by eye and found to be neither people nor animals.

\textbf{A few objects supply most repeats.} Most objects never produced a hit, but 10 of the 154 gave 55 of the 88 hits (Fig.~\ref{fig:recur}a). They were patches of warm ground, sunlit branch tips, stumps, and springs in snow, found at 7 of the 14 sites. If frames were independent with the same mean rate, 0.7\,\% of objects would collect three or more hits in 12 frames; 4.5\,\% did.

\textbf{Recurrence varies between collections.} In the first collection's forest places, none of 82 objects produced a hit in 12 later frames. The collections differ in camera, height, season and light, and we cannot tell which matters. We therefore treat the BAMBI rates as one measured case, obtained with a detector outside its training data.

\textbf{Counts rank but do not confirm.} In the first collection, ordering people and false alarms by hits in 12 frames was wrong in 14 [4, 25]\,\% of pairs, against 50\,\% at random. The tail is the problem: at the alarm score, 5 of 78 BAMBI forest objects seen in 24 later frames fired in every one, as did 6 of 15 labeled people. No threshold on the count separates those objects from a person.

\section{Simulation Design}\label{sec:design}
\textbf{Paired searches.} A fleet simulator flies 17 drones for 120\,min over 0.44\sqkm{} of forest cut from lidar canopy maps~\cite{neon} and records every follow-up sequence. An event model then replays the reviewer and ground teams on that record, once per policy. All policies see the same hits at the same times and would receive the same verdict on the same object. The person is placed by lost-person statistics~\cite{koester}. The rates at which the detector responds to that person, and the radio losses, are assumed values, not field measurements (Appendix~\ref{app:inputs}). In the base case, two teams serve one reviewer who needs 10\,s per image, rejects a person with probability 0.10 and accepts a persistent false alarm with probability 0.07.

\textbf{Carrying rates over.} We fitted a beta distribution to the hit rates of the 154 objects. The people in the BAMBI flights mostly stood in the open, whereas the simulated person is mostly under trees and is hit less often, so the rates can be transferred in two ways. The \emph{empirical-rate} regime uses them as measured. The \emph{ratio-scaled} regime shrinks them to keep the measured contrast with a person: 0.10 for all false alarms in the planned runs, and 0.07 for the inspected objects in a later rerun. A third regime, \emph{synthetic stress}, gives every object 0.44 times a person's hit rate, which is harsher than our imagery suggests.

\textbf{Density is assumed.} It ran from 35 to 27,000 objects per\sqkm{} at the measured sites, too wide a range to fix one value. We use 150 and 450. Consecutive frames in ordinary search flight also overlap. The main runs count each in full, and a second set gives them a weight of 0.3.

\textbf{Two sets of conditions.} \emph{Fixed scenarios} change one or two inputs at a time and use 900 forest worlds with four missions each. The \emph{designed settings} are 600 random draws of the event model's inputs, with 300 missions each: one to five teams, up to 500 false alarms per\sqkm, 5 to 300\,s per review, up to 35\,\% false rejections, and mean image delays of up to 30\,min. They span a range that includes many slow verdicts; how often each condition arises in real searches is unknown. \emph{Regret} is the time a policy loses against the best policy tested in a setting.

\textbf{Fixed in advance.} The policies, five hypotheses with their limits, and the scoring were fixed before any mission on the three test forests was simulated. All five held in the main runs, and one did not hold under the frame-overlap check (Appendix~\ref{app:hyp}). Other results are descriptive.

\section{Why More Looks Are Not Enough}\label{sec:ceiling}
\begin{figure*}[t]\centering
\includegraphics[width=0.92\textwidth]{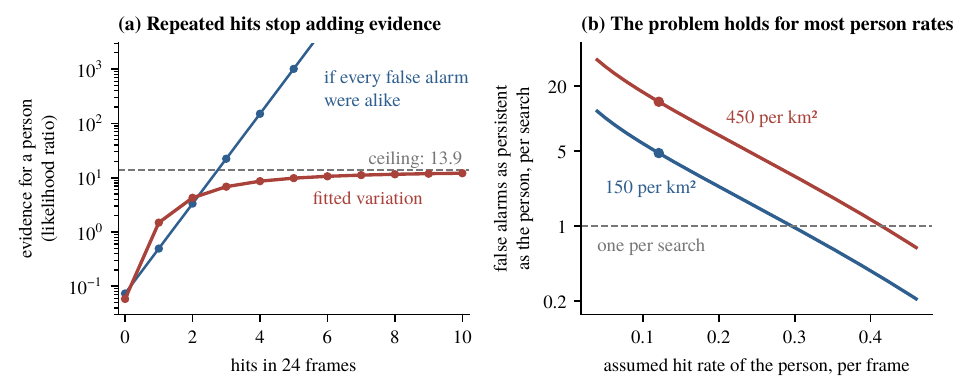}
\caption{\textbf{Repeated detections run into a ceiling that a review does not share.} (a)~Factor by which the hits in 24 frames multiply the odds that a candidate is the person, with the fitted variation between false-alarm objects and with every object given the same mean rate. (b)~Expected number of false alarms in one search area that are as persistent as the person, against the person's assumed hit rate. Dots mark the value used in the simulations.}\label{fig:ceiling}
\end{figure*}

A dispatch rule on a count treats each new hit as fresh evidence. In statistical terms, acting is justified once the odds that a candidate is the person exceed the cost of a wrong trip relative to the gain from a right one, and for suitable evidence this is a threshold on the count~\cite{karlin}. The question is whether the count can ever reach that threshold.

\textbf{A ceiling on the evidence.} Let the person be hit with probability $p$ per frame. Let false-alarm objects differ in their hit rates, with a share $w$ of them hit at the same rate $p$, and let frames be independent once an object's rate is fixed. For any record $h$ of hits and misses, however long,
\begin{equation}
\Lambda(h)=\frac{\Pr(h\mid\text{person})}{\Pr(h\mid\text{false alarm})}\le\frac{1}{w}.
\label{eq:ceiling}
\end{equation}
The proof is one line: false alarms with rate $p$ produce $h$ exactly as often as the person does, so $\Pr(h\mid\text{false alarm})\ge w\Pr(h\mid\text{person})$. The likelihood ratio $\Lambda$ is the factor by which the record multiplies the odds of a person. More frames can bring it closer to the ceiling but never past it.

\textbf{What the imagery implies.} In the empirical-rate regime, $w=0.072$ and the ceiling is 13.9. Two hits in 24 frames multiply the odds by 4.3, and six by 10.6 (Fig.~\ref{fig:ceiling}a). If every false alarm had the same mean rate, six hits would multiply them by several thousand. That is the error in treating repeats as independent confirmations.

One verdict from the assumed reviewer multiplies the odds by $0.90/0.07=12.9$, nearly the most that unlimited looking could add. Because the reviewer's errors are assumed not to depend on the count, the two factors multiply. This explains the policies in Section~\ref{sec:problem}: two hits can justify the reversible step of letting a team start, while confirmation needs a source of evidence that does not repeat the detector's mistake.

\textbf{Dependence on the person's hit rate.} The rate of 0.121 is an assumption, so we vary it. At 150 objects per\sqkm, a search area of 0.44\sqkm{} holds on average 4.8 false alarms as persistent as the person (Fig.~\ref{fig:ceiling}b). The number is 10.2 for a rate of 0.05 and still 1.0 for 0.30. It falls to 0.2 at 0.454, the value assumed for open ground, where a count could come close to confirming a person. The argument therefore concerns people who are partly hidden. We derived this section after the simulations; it explains their results and was not a prediction.

\section{Results}
\begin{figure*}[t]\centering
\includegraphics[width=\textwidth]{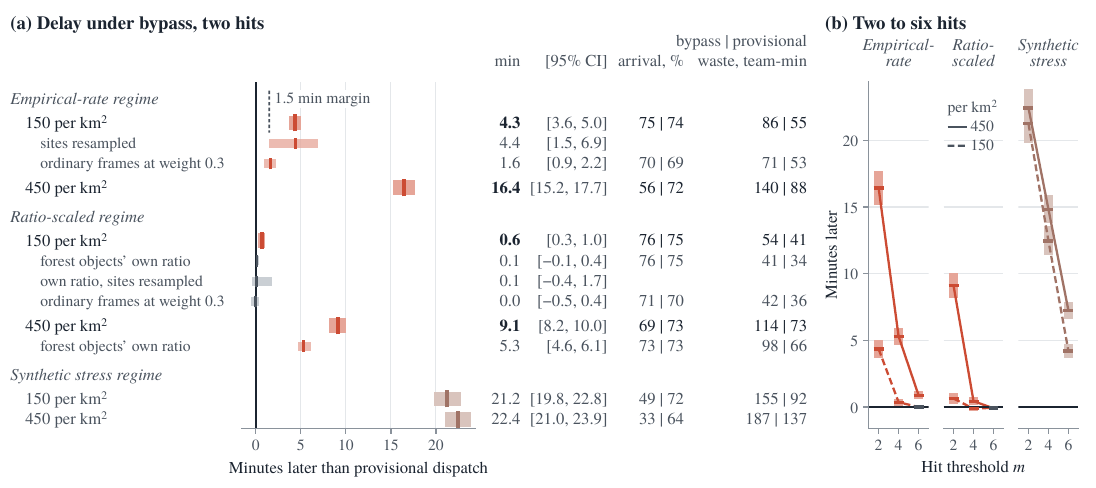}
\caption{\textbf{Dropping the review costs time where false alarms repeat often, and little or none where they are sparse and weak.} (a)~Bypass minus provisional dispatch in mean time to arrival, both at two hits, with paired 95\,\% intervals (grey if they include zero). Bold rows are the planned runs of the two empirically informed regimes; each row below them changes one assumption. Dashed: the margin set in advance for the first row. (b)~The same difference at two, four and six hits. Densities are assumed, and the stress regime is synthetic.}\label{fig:bypass}
\end{figure*}

\subsection{What is the review worth?}
At two hits and 150 objects per\sqkm, a team arrives 4.3 [3.6, 5.0]\,min later under bypass than under provisional dispatch in the empirical-rate regime (Fig.~\ref{fig:bypass}). Candidates that a reviewer would have rejected stay on the list, and teams keep walking to them. At 450 objects the delay is 16.4 [15.2, 17.7]\,min, mostly because no team arrives at all: arrival probability falls from 72 to 56\,\%.

The smaller figure depends on assumptions. Resampling the imaging sites widens its interval to [1.5, 6.9]\,min. Giving overlapping frames a weight of 0.3 reduces it to 1.6 [0.9, 2.2]\,min. In the ratio-scaled regime it is 0.6 [0.3, 1.0]\,min, or 0.1 [$-$0.1, 0.4] with the inspected objects' ratio. At 450 objects the cost stays between 4 and 16\,min in every variant.

Requiring six hits makes bypass nearly free in the regimes with measured rates (Fig.~\ref{fig:bypass}b), but it does not replace the reviewer. In the empirical-rate regime at 150 objects, 13.8 of the 14.8 images per mission fall below that threshold. Dropping them for want of a reviewer raises the mean time to arrival from 55.1 to 88.4\,min, because most people never collect six hits.

The review is worth less when the reviewer is worse. One who accepts three false alarms in five, instead of 7\,\%, removes most of the benefit.

\subsection{What is leaving early worth?}
One might expect provisional dispatch to save the time a verdict takes. With a 10-s reviewer there is little to save, yet in the empirical-rate regime at 150 objects it is 1.7 [1.0, 2.4]\,min faster than review-gated dispatch. If the reviewer never rejected a person, it would be \emph{slower}, by 2.1 [1.8, 2.4]\,min. The advantage comes from people whom the reviewer would have turned away: a team that has already left continues and finds them. Over the designed settings, 5.5 of the 7.4\,min gained come from missions in which the reviewer rejects the person.

This recovery is paid for with trips to false alarms. At 450 objects in the empirical-rate regime the price exceeds the gain, and provisional dispatch is 1.6 [0.9, 2.2]\,min slower than waiting.

\begin{figure*}[t]\centering
\includegraphics[width=\textwidth]{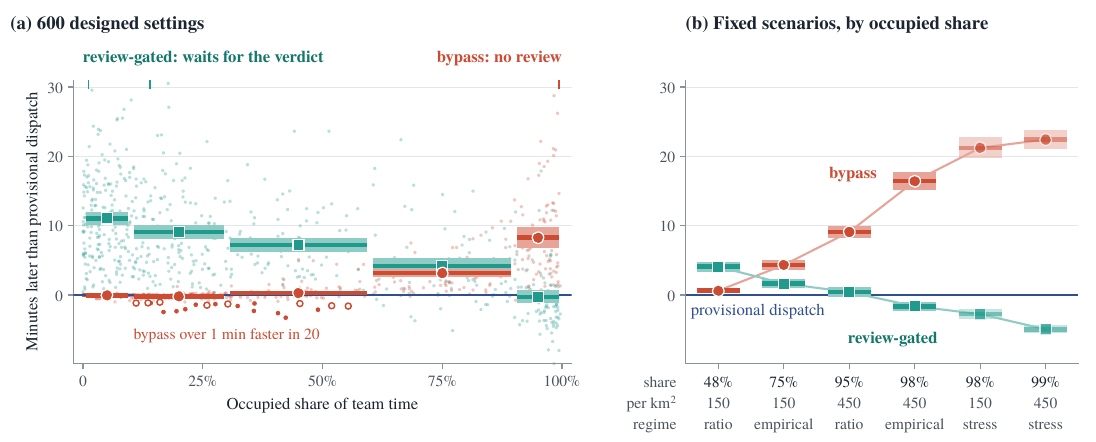}
\caption{\textbf{Waiting costs most while teams are free; skipping the review costs most once false alarms fill their time.} Mean time to arrival at two hits minus that of provisional dispatch; below zero, the policy is faster. (a)~The 600 designed settings: one pale dot of each color per setting, with means and 95\,\% intervals over groups. Large red dots are the 20 settings in which bypass is more than a minute faster, open if the setting's own interval includes zero; ticks at the top mark values beyond the axis. (b)~Six fixed scenarios in order of occupied share; pale, the synthetic stress regime.}\label{fig:busy}
\end{figure*}

\subsection{Which decision matters when?}
The two gains move in opposite directions as teams become busier (Fig.~\ref{fig:busy}). We measure this by the \emph{occupied share}: the share of team time that false alarms take when nobody is missing and every candidate with two hits is dispatched without review. In the 343 designed settings with a share below 30\,\%, keeping the review gains nothing and leaving early saves 10.2 [9.5, 10.9]\,min. In the 91 settings at 90\,\% or more, the review is worth 8.3 [6.9, 9.9]\,min and leaving early nothing measurable. In the fixed scenarios, neither density nor hit rate alone produces this ordering.

\subsection{Which policy should a search use?}
\begin{table}[t]\centering\small
\caption{Results over the 600 designed settings. Arrival: missions in which a team arrives. Regret: 95th percentile over settings. Waste: team-minutes per mission with nobody missing. Times in minutes.}\label{tab:policies}
\setlength{\tabcolsep}{4pt}
\begin{tabular}{@{}lcccc@{}}\toprule
Policy & Time & Arrival & Regret & Waste\\\midrule
Review-gated & 89.5 & 48\,\% & 21.1 & 33\\
Secondary review & 87.4 & 52\,\% & 18.1 & 40\\
Bypass, $m=2$ & 83.8 & 54\,\% & 13.9 & 117\\
Provisional, $m=2$ & 82.1 & 57\,\% & 5.3 & 106\\
Combined & \textbf{80.7} & \textbf{59\,\%} & \textbf{1.1} & 123\\\bottomrule
\end{tabular}
\end{table}
The combined policy is the fastest and most consistent on average (Table~\ref{tab:policies}). Most of its 8.8-min lead over review-gated dispatch comes from people whom the latter never reaches. Most of the speed comes from leaving early: provisional dispatch alone takes 82.1\,min, and ranking, reassignment and secondary review add 0.3 to 0.7\,min each. Their larger contribution is to adverse settings, where they cut the 95th-percentile regret from 5.3 to 1.1\,min. When 14 policy families were tuned with equal effort on separate settings, the combined policy's family again came first.

The price is effort: with nobody missing, 123 team-minutes per mission against 33, and 42 reviews instead of 23. Bypass at two hits is both slower and more wasteful than provisional dispatch at two hits.

\textbf{Where waiting catches up.} In the 38 settings with an occupied share of at least 90\,\% and reviews under 30\,s, the combined policy and secondary review are level (0.3 [$-$0.7, 1.3]\,min), although secondary review wastes 153 team-minutes against 299. Under synthetic stress at 150 objects, secondary review leads by 2.1\,min when only 70\,\% of walking teams can be contacted and by 3.3 when 30\,\% can. It loses its advantage when images arrive late or reviews are slow.

\textbf{A second reviewer must add information.} In the same regime, immediate secondary review gains 4.2\,min over review-gated dispatch when the two reviewers err independently, and only 0.4 when the second repeats the first.

\section{Discussion}
\textbf{The count should release a team, not replace the review.} While the teams had slack, two hits were a good moment to let a free one leave. They were also reached by just those objects for which a reviewer is needed, and the ceiling of Section~\ref{sec:ceiling} means that waiting for more hits would not have removed them. With the review running on, a wrong start costs only the trip already under way.

\textbf{Practical reading.} If false alarms leave the teams slack, or nobody can say beforehand, and speed comes first, the combined policy is the choice. If false alarms take nearly all team time, reviews are short and an independent second reviewer is available, secondary review is as fast at about half the waste. Where effort must stay low, secondary review wastes little more than waiting for a single verdict and is faster on average. By the same reasoning, a verifying robot with a different sensor or viewpoint should be worth more than one that is merely faster, although we have not simulated one.

\subsection*{Limitations}
\begin{itemize}
\item \textbf{The reviewer is assumed.} We found no source for both error rates of people who judge crops from a person detector. Whether reviewers are deceived by the objects that deceive the detector, and how often two make the same mistake, is unknown. The comparison of one review with many looks also assumes that its errors do not depend on the count. The value of early departure rests on the first error rate and that of secondary review on the second.
\item \textbf{Person detection is assumed.} The simulated person's alarm and hit rates were not measured in flight. They decide how quickly a person becomes a candidate and how strong a false alarm is by comparison, so every arrival time depends on them. The simulations use one value for each kind of canopy; only the argument of Section~\ref{sec:ceiling} was checked over a range.
\item \textbf{Recurrence is one measured case.} The rates come from 14 sites, one viewing direction and one detector outside its training data. The two ways of transferring them disagree about whether bypass costs anything at the lower density.
\item \textbf{The simulation is simplified.} Teams walk in straight lines, every observation is matched to the right object, and a team counts as arrived where the person was first seen, although one person in four walks on. The simulator can hide a person for a whole mission but never a persistent false alarm.
\item \textbf{Idle teams wait at no cost.} Where they would be searching, every wasted minute has a price.
\end{itemize}
The minutes therefore compare policies within a model and do not forecast an operation.

\section{Conclusion}
A few false alarms keep returning, and repetition alone cannot tell them from a person, however often a drone looks. A dispatch policy can still use the count if it keeps two decisions apart. Letting a team leave early, with the review kept, reached people whom the reviewer had wrongly rejected. Letting the count replace the review gave false alarms a claim on the teams that nothing could withdraw. How much that costs depends on how strongly and how densely false alarms recur. The measurements most needed next are the error rates of real reviewers on recurring false alarms, the density of such objects across forests, and a logged exercise with real teams.

\appendix
\section{Main Inputs}\label{app:inputs}
Table~\ref{tab:inputs} lists the inputs that matter most. Only the recurrence of false alarms was measured, from public imagery. The person-detection, transient and radio values are assumptions; no flights were made for this study.

\begin{table}[h]\centering\small
\caption{Main inputs of the base case.}\label{tab:inputs}
\setlength{\tabcolsep}{3pt}
\begin{tabular}{@{}>{\raggedright\arraybackslash}p{0.43\columnwidth}>{\raggedright\arraybackslash}p{0.31\columnwidth}l@{}}\toprule
Input & Value & Basis\\\midrule
Person hit rate, under trees & 0.121 per frame & assumed\\
Person alarm rate, under trees & 0.38 per frame & assumed\\
Transient false alarms & 2.5 per drone-min & assumed\\
Persistent hit rate, empirical & Beta(0.140, 4.868), capped at person's & imagery\\
Persistent density & 150, 450 per\sqkm & assumed\\
Person never in view (open, sparse, dense canopy) & 0.05, 0.20, 0.40 & assumed\\
Review time & 10\,s & assumed\\
False rejection & 0.10 & assumed$^a$\\
False acceptance & 0.07 & assumed$^a$\\
Teams; walking speed & 2; 23\,m/min & assumed\\
Search of a place & 5\,min & assumed\\\bottomrule
\end{tabular}

\smallskip\raggedright\footnotesize $^a$ Our derivation from~\cite{gotovac} suggests roughly 0.2 and 0.07 for the average participant.
\end{table}

\section{Hypotheses and Checks}\label{app:hyp}
\begin{table}[h]\centering\small
\caption{Hypotheses fixed in advance, with ordinary frames at full weight and at 0.3.}\label{tab:hyp}
\footnotesize\setlength{\tabcolsep}{3pt}
\begin{tabular}{@{}>{\raggedright\arraybackslash}p{0.39\columnwidth}ll@{}}\toprule
Hypothesis & Weight 1 & Weight 0.3\\\midrule
H1. Under stress at 150, keeping the review removes over 0.7 of bypass's loss & 0.89 [0.86, 0.91] & 0.91 [0.87, 0.97]\\
H2. Tripling density at equal accepted density changes the wait by under 1/3 of what tripling accepted density does & $-$0.03 [$-$0.06, 0.01] & 0.03 [$-$0.02, 0.07]\\
H3. Secondary review with half of verdicts copied beats review-gated (min) & $-$2.4 [$-$2.9, $-$1.9] & $-$3.0 [$-$3.9, $-$2.1]\\
H4. Bypass's 95th-pct.\ regret exceeds provisional's by over 5\,min & 8.7 [6.8, 11.3] & uses both\\
H5. Empirical-rate at 150: bypass costs over 1.5\,min & 4.3 [3.6, 5.0] & 1.6 [0.9, 2.2]\\\bottomrule
\end{tabular}
\end{table}
All five held in the main runs (one-sided tests on 4000 resamples, Holm-corrected $p=0.0012$ each, the smallest value possible). H5 is not demonstrated at a weight of 0.3 ($p=0.40$, uncorrected). The analyses by occupied share were made after these tests on the recorded runs, so they locate a gain without isolating its cause.

As a software check, we compared the event model with a second implementation until the two agreed mission by mission for all 14 policies. This exposed five faults, and the policies were tuned again after their correction. A separate model that predicts waits from false-alarm load is omitted here; it passed one of two tests set in advance and failed the other.

\begin{thebibliography}{99}\small\setlength{\itemsep}{2pt}\setlength{\parsep}{0pt}
\bibitem{kriheli} B. Kriheli, E. Levner, and A. Spivak, ``Optimal search for hidden targets by unmanned aerial vehicles under imperfect inspections,'' \emph{American Journal of Operations Research}, 6(2):153--166, 2016.
\bibitem{saying} N. Cheng, ``Saying only what the robot saw: Evidence-grounded navigation explanations with blinded expert audit,'' in \emph{TRUSTMORE Workshop, IEEE BigData}, 2026.
\bibitem{bambidata} C. Praschl et al., ``The BAMBI dataset: Multimodal nadir UAV-recordings of forest wildlife (parts 1 to 8),'' Zenodo, version 2.0.0, 2026. Part 1: doi:10.5281/zenodo.21874826.
\bibitem{stone} L. D. Stone and J. A. Stanshine, ``Optimal search using uninterrupted contact investigation,'' \emph{SIAM Journal on Applied Mathematics}, 20(2):241--263, 1971.
\bibitem{dobbie} J. M. Dobbie, ``Some search problems with false contacts,'' \emph{Operations Research}, 21(4):907--925, 1973.
\bibitem{kress} M. Kress, K. Y. Lin, and R. Szechtman, ``Optimal discrete search with imperfect specificity,'' \emph{Mathematical Methods of Operations Research}, 68(3):539--549, 2008.
\bibitem{kalbaugh} D. V. Kalbaugh, ``Optimal search among false contacts,'' \emph{SIAM Journal on Applied Mathematics}, 52(6):1722--1750, 1992.
\bibitem{khosravi} M. Khosravi, R. Arora, S. Enayati, and H. Pishro-Nik, ``A search and detection autonomous drone system: from design to implementation,'' arXiv:2211.15866, 2022.
\bibitem{politser} P. Politser, ``Reliability, decision rules, and the value of repeated tests,'' \emph{Medical Decision Making}, 2(1):47--69, 1982.
\bibitem{velez} J. Velez, G. Hemann, A. S. Huang, I. Posner, and N. Roy, ``Modelling observation correlations for active exploration and robust object detection,'' \emph{Journal of Artificial Intelligence Research}, 44:423--453, 2012.
\bibitem{teacy} W. T. L. Teacy, S. J. Julier, R. De Nardi, A. Rogers, and N. R. Jennings, ``Observation modelling for vision-based target search by unmanned aerial vehicles,'' in \emph{AAMAS}, pp. 1607--1614, 2015.
\bibitem{schedl} D. C. Schedl, I. Kurmi, and O. Bimber, ``An autonomous drone for search and rescue in forests using airborne optical sectioning,'' \emph{Science Robotics}, 6(55):eabg1188, 2021.
\bibitem{turner} J. Turner et al., ``Ambulance response programme: Evaluation of phase 1 and phase 2, final report,'' School of Health and Related Research, University of Sheffield, 2017.
\bibitem{blackstone} E. A. Blackstone, S. Hakim, and B. Meehan, ``Burglary reduction and improved police performance through private alarm response,'' \emph{International Review of Law and Economics}, 63:105930, 2020.
\bibitem{argon} N. T. Argon and S. Ziya, ``Priority assignment under imperfect information on customer type identities,'' \emph{Manufacturing \& Service Operations Management}, 11(4):674--693, 2009.
\bibitem{taylor} I. D. S. Taylor and J. G. C. Templeton, ``Waiting time in a multi-server cutoff-priority queue, and its application to an urban ambulance service,'' \emph{Operations Research}, 28(5):1168--1188, 1980.
\bibitem{mclay} L. A. McLay and M. E. Mayorga, ``A model for optimally dispatching ambulances to emergency calls with classification errors in patient priorities,'' \emph{IIE Transactions}, 45(1):1--24, 2013.
\bibitem{royston} P. Royston and M. K. B. Parmar, ``Restricted mean survival time: an alternative to the hazard ratio for the design and analysis of randomized trials with a time-to-event outcome,'' \emph{BMC Medical Research Methodology}, 13:152, 2013.
\bibitem{aosdata} D. C. Schedl, I. Kurmi, and O. Bimber, ``Data: Search and rescue with airborne optical sectioning,'' Zenodo, 2020. doi:10.5281/zenodo.4024677.
\bibitem{bambi} C. Praschl et al., ``The BAMBI dataset: Multimodal nadir UAV-recordings of forest wildlife,'' in \emph{NeurIPS, Evaluations and Datasets Track}, 2026.
\bibitem{hituav} J. Suo, T. Wang, X. Zhang, H. Chen, W. Zhou, and W. Shi, ``HIT-UAV: A high-altitude infrared thermal dataset for unmanned aerial vehicle-based object detection,'' \emph{Scientific Data}, 10:227, 2023.
\bibitem{neon} National Ecological Observatory Network, ``Ecosystem structure (DP3.30015.001), RELEASE-2026,'' 2026. doi:10.48443/8qst-0w84.
\bibitem{koester} R. J. Koester, \emph{Lost Person Behavior: A Search and Rescue Guide on Where to Look}. dbS Productions, 2008.
\bibitem{karlin} S. Karlin and H. Rubin, ``The theory of decision procedures for distributions with monotone likelihood ratio,'' \emph{The Annals of Mathematical Statistics}, 27(2):272--299, 1956.
\bibitem{gotovac} S. Gotovac, D. Zelenika, \v{Z}. Maru\v{s}i\'c, and D. Bo\v{z}i\'c-\v{S}tuli\'c, ``Visual-based person detection for search-and-rescue with UAS: Humans vs.\ machine learning algorithm,'' \emph{Remote Sensing}, 12(20):3295, 2020.
\end{thebibliography}
\end{document}